\documentclass[10pt,twocolumn,letterpaper]{article}
\usepackage[letterpaper,textwidth=6.875in,textheight=8.875in,centering,columnsep=0.3125in]{geometry}
\usepackage{iftex,graphicx,cuted,currfile}
\ifXeTeX
\usepackage{fontspec}
\IfFontExistsTF{Times New Roman}{\setmainfont{Times New Roman}}{\setmainfont{TeX Gyre Termes}}
\else
\usepackage{times}
\fi
\usepackage[dvipsnames]{xcolor}
\usepackage[numbers,sort&compress]{natbib}
\usepackage[font=small,labelsep=period]{caption}
\usepackage[font=footnotesize]{subcaption}
\usepackage[shortlabels,inline]{enumitem}
\usepackage[hyphens]{url}
\usepackage{xspace}
\usepackage{booktabs}
\usepackage{multirow}
\usepackage{amsmath,amssymb}
\usepackage{bm}

\newcommand{\paper}{\mbox{WorldRW}\xspace}

\newcommand{\M}{\mathcal{S}}
\newcommand{\V}{\mathcal{V}}
\newcommand{\N}{\mathcal{N}}
\newcommand{\Ov}{\mathcal{O}}

\newcommand{\G}{\mathcal{G}}
\newcommand{\Enc}{\mathcal{E}}
\newcommand{\x}{\mathbf{x}}
\newcommand{\f}{\mathbf{f}}

\newcommand{\s}{\mathbf{s}}
\newcommand{\cc}{\mathbf{c}}
\newcommand{\g}{\mathbf{g}}

\newcommand{\parhead}[1]{\par\smallskip\noindent\textbf{#1}\enspace}

\makeatletter\providecommand{\@setmarks}{}\makeatother
\definecolor{ink}{rgb}{0.06,0.32,0.39}
\usepackage[breaklinks,colorlinks,allcolors=ink,
 pdftitle={WorldRW: Consistent Long-Range World Generation by Learning to Read and Write an Online 3D Gaussian Scene},
 pdfauthor={Jiahua Dong, Shuai Tang, Yu-Xiong Wang}]{hyperref}
\usepackage[capitalize,nameinlink]{cleveref}
\crefname{section}{Sec.}{Secs.}
\crefname{table}{Tab.}{Tabs.}
\title{\Large\bfseries WorldRW: Consistent Long-Range World Generation by Learning to\\Read and Write an Online 3D Gaussian Scene}
\author{Jiahua Dong$^{1}$\thanks{This work was primarily conducted during an internship at Google.}\qquad Shuai Tang$^{2}$\qquad Yu-Xiong Wang$^{1}$\\[4pt]
\small $^{1}$University of Illinois Urbana-Champaign \qquad $^{2}$Google}
\date{}
\begin{document}
\maketitle
\begin{strip}
\vspace{-40pt}
\centering
\includegraphics[width=\linewidth]{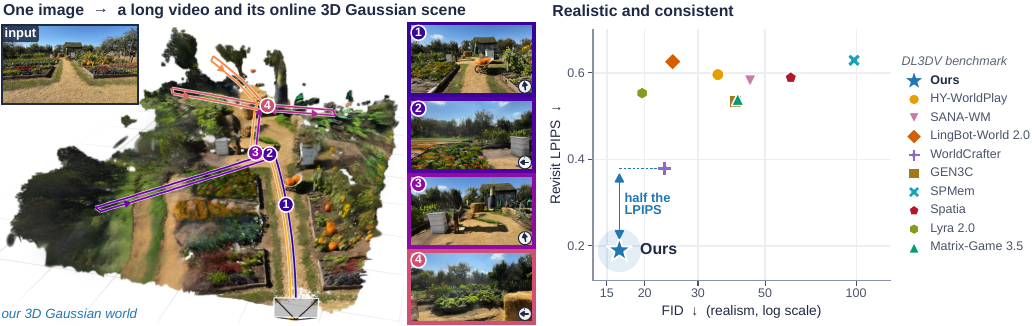}
\par\vspace{-4pt}
\captionsetup{hypcap=false}
\captionof{figure}{\textbf{\paper} turns a single image into a long, camera-controlled video and, while it generates, into one
explicit 3D Gaussian scene, which also serves as its memory. \emph{Left}. The frames on the right of the scene are generated
at the numbered camera positions. \emph{Right}, on the DL3DV benchmark, \paper has both the lowest FID of the outgoing frames and
the lowest revisit LPIPS, the difference between the outgoing and the return frames.}
\captionsetup{hypcap=true}
\label{fig:teaser}%
\par\vspace{-6pt}
\end{strip}

\begin{abstract}
Video world models can turn a single image into a long, camera-controlled exploration, but keeping the generated world consistent as
it is extended remains difficult. This requires a memory of what has been generated, yet existing memories either hold no explicit scene or are accumulated from per-frame predictions of
limited fidelity, and the errors that enter them early are rarely corrected. A 3D Gaussian scene, in contrast, provides an explicit, dense 3D prior and is differentiably renderable, so revising it can be learned directly from images. Building on this, we present \paper, a video world model that uses
one consolidated 3D Gaussian scene as its memory and learns to read and write it throughout generation. A feed-forward scene updater writes each
generated segment into the scene and revises the earlier content it overlaps. A generator trained in a closed loop reads the scene,
taking the layout of the world from it and repairing its local errors instead of reproducing them. The same scene serves as a 3D
output that can be explored during generation. Experiments on DL3DV and RealEstate10K show that \paper outperforms recent world
models in both consistency and realism. The advantage holds on out-of-domain scenes from Mip-NeRF 360 and Tanks and Temples. A distilled four-step student keeps this consistency at 7 fps, and on real video, the updater alone outperforms
existing online feed-forward 3D Gaussian reconstruction methods. Together, these results make a revisable 3D Gaussian scene a
practical memory for consistent long-range world generation. The project page is available at \href{https://worldrw.github.io/}{https://worldrw.github.io/}.
\end{abstract}

\section{Introduction}
\label{sec:intro}

World models generate environments that a user or an agent can explore, with applications in content creation, virtual reality and simulation for embodied agents~\cite{nvidia2025cosmos,deepmind2025genie3,dong2026egoscaling}. With large video generators as
backbones~\cite{wan2025wan,nvidia2025cosmos}, recent video world models turn a single image or a text prompt into a world that follows camera
motion or actions~\cite{sun2025worldplay,mao2025yume15}. However, keeping such a world consistent over
long explorations remains a core challenge, since the model has to extend it autoregressively as new camera inputs arrive.

This requires a model to remember what it has generated.
Context-based methods keep recent frames, retrieve past ones, or compress the history into learned tokens or a recurrent
state~\cite{sun2025worldplay,robbyant2026lingbot2,zhu2026sanawm,mao2025yume15,xiao2025worldmem,li2025vmem,yu2026worldcrafter}.
They hold no explicit scene, so a revisited place is generated again and can look different the second time. Methods based on a 3D
memory instead write the generated frames into an explicit 3D
representation~\cite{ren2025gen3c,huang2025voyager,zhao2026spatia,wu2025spmem,lv2026octworld,chung2025luciddreamer,yu2025wonderworld} and
read it by conditioning the next frames on its rendering at the new cameras.
Because the representation is often of limited fidelity, the condition that the generator reads can be sparse,
reveal occluded surfaces, and show the same surface twice where the frames disagree. Regions first seen from far away or partly
occluded are written into the memory with errors, which are rarely revised when later frames show them more clearly.
The generator reproduces these errors as it extends the world, and its frames are written back in turn, so the errors of the
generation and of the memory reinforce each other over the exploration.

To stop errors from accumulating in this loop, we propose \paper, a long-range world generation framework that uses one 3D
Gaussian scene~\cite{kerbl20233dgs} as its memory. Unlike context-based memories or per-frame point clouds, a Gaussian
scene gives the generator a dense 3D reference of the world, and its differentiable rendering lets the revision of the scene be
trained against real frames. Built online, the scene is also a native 3D output of the world generated so far. On this scene, we learn both the write and the read.

\begin{figure*}[t]
\centering
\includegraphics[width=\linewidth]{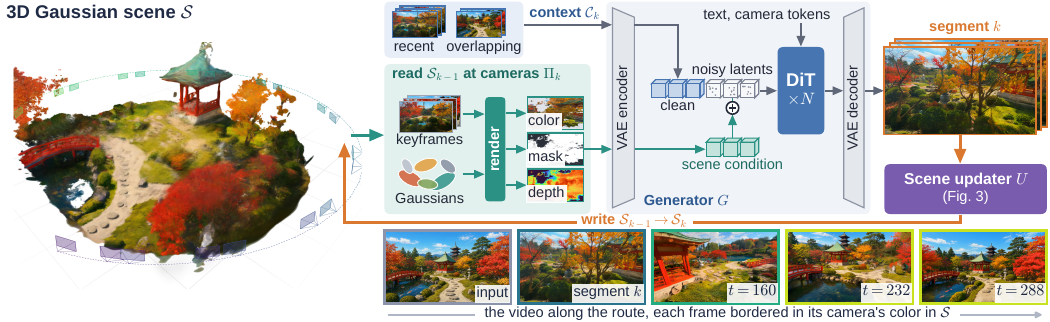}
\par\vspace{-4pt}
\caption{\textbf{Overview.} \paper keeps one 3D Gaussian scene $\M$ that is built online. To generate a new video segment $k$,
the generator reads the scene so far, $\M_{k-1}$, at the new cameras, taking depth and visibility from the Gaussians and colors
from the keyframes, and combines this scene condition with the context frames $\mathcal{C}_k$ (\cref{sec:generator}). The scene
updater then writes the new frames into the scene and revises the earlier views they overlap, which gives $\M_k$
(\cref{sec:updater}).}
\label{fig:overview}
\par\vspace{-6pt}
\end{figure*}

Learning the write and the read each poses a challenge. To revise early errors as the exploration continues, the write has to
integrate each new segment, the frames generated for one set of new cameras, into a scene that it only partly agrees with. We
therefore introduce a feed-forward scene updater. Instead of appending the Gaussians of each new
segment, it predicts the new views jointly with the earlier content they overlap and revises that content, so that the scene does
not show the same surface twice where views disagree. To take the layout of the world from the scene without reproducing its
errors, the generator has to read a scene that still has local errors, while its context frames drift from it. A generator trained
only on real video, where the conditions agree with the target, learns to copy them. We therefore train it on samples whose scene
condition has local errors or whose context frames come from closed-loop rollouts and drift from the scene, while the target stays
the real frames. Copying errors no longer matches the target, so the generator learns to repair them and follow the scene.

Experiments on DL3DV~\cite{ling2024dl3dv} and RealEstate10K~\cite{zhou2018stereo} show that \paper achieves the lowest FID, the highest consistency when the camera returns
to a place (\cref{fig:teaser}) and the lowest camera error among nine recent world models, as well as the lowest loop-closure error on orbits.
Writing the scene takes under a tenth of the full model's time, and a distilled four-step student keeps the consistency of the
full model at 7 fps. Our contributions are as follows:
\begin{itemize}
\item We propose \paper, a long-range world generation framework that uses one online 3D Gaussian scene as its memory and as a
native 3D output. Learning to write and read this scene keeps revisited places consistent.
\item We introduce a feed-forward scene updater that revises the earlier content that new views overlap instead of appending to
it. On real video, it outperforms existing online feed-forward 3D Gaussian reconstruction methods.
\item We develop a closed-loop training scheme with which the generator follows the scene despite drifted context and
repairs local scene errors instead of reproducing them.
\end{itemize}

\section{Related Work}
\label{sec:related}

\subsection{Video world models}
Camera- or action-conditioned video diffusion models~\cite{he2024cameractrl,wang2024motionctrl} and recent world
models~\cite{sun2025worldplay,mao2025yume15,deepmind2025genie3,robbyant2026lingbot,robbyant2026lingbot2,zhu2026sanawm} built on
large video backbones~\cite{wan2025wan,nvidia2025cosmos} turn an image or text into a navigable video. To narrow the gap between
training on real context and generating from their own outputs, Diffusion Forcing~\cite{chen2024diffusionforcing} trains with
independently noised context, Self Forcing~\cite{huang2025selfforcing,cui2026selfforcingpp} on the model's own rollouts, Stable
Video Infinity~\cite{li2026svi} on its recycled errors, and Lyra~2.0~\cite{shen2026lyra2} with self-denoised context frames. These
schemes make the generator robust to artifacts in its context but act on the context alone. \paper also trains on its own rollouts but conditions the generator on an explicit 3D scene,
which indicates the layout of the world where the context has drifted.

\subsection{Memory in world models}
Context-based memories keep or retrieve past frames~\cite{xiao2025worldmem,li2025vmem} or compress the history into learned
tokens~\cite{yu2026worldcrafter}. 3D memories instead build an explicit representation from the generated frames and render it at
the next cameras, as point clouds~\cite{yu2025viewcrafter,ren2025gen3c,huang2025voyager,zhao2026spatia,wu2025spmem,shen2026lyra2},
TSDFs~\cite{lv2026octworld}, latent features or image patches anchored in
3D~\cite{yu2026mosaicmem,chen2026robustdreamer,liu2026matrixgame35} or a latent voxel grid
generated together with the frames~\cite{garcin2026persist}. Methods that generate a 3D scene from text or an image keep it in the same
way, extending it one outpainted view at a time~\cite{hollein2023text2room,fridman2023scenescape,chung2025luciddreamer,yu2024wonderjourney,yu2025wonderworld}
or reconstructing it from the generated video
afterwards~\cite{liang2025wonderland,schneider2025worldexplorer,bahmani2026lyra,hyworld2026hyworld2,shen2026lyra2}. Most of these
memories are only extended as generation proceeds, and a few methods attempt to correct their errors.
Spatia~\cite{zhao2026spatia} re-estimates its point cloud from all generated frames, concurrent L3G-World~\cite{choi2026l3gworld}
updates its memory with a learned model, and Robust Dreamer~\cite{chen2026robustdreamer} trains the generator to tolerate
synthesized deviations of its memory. \paper learns to revise a persistent 3D Gaussian scene and explicitly trains the generator to correct local memory errors and resist accumulated context drift.
The same scene serves as an explorable 3D output throughout generation.

\subsection{Feed-forward 3D reconstruction}
Feed-forward models predict pixel-aligned 3D Gaussians~\cite{kerbl20233dgs} from posed
images~\cite{charatan2024pixelsplat,chen2024mvsplat,xu2025depthsplat,wang2024freesplat}, refine them recurrently from their
rendering error~\cite{xu2025resplat}, or predict point maps~\cite{wang2024dust3r,wang2025vggt} or depth and ray
maps~\cite{lin2025da3} together with the cameras from unposed images. Online variants process a video incrementally and carry a
spatial memory~\cite{wang2025spann3r,wu2025point3r}, a recurrent state~\cite{wang2025cut3r} or cached
tokens~\cite{zhuo2026streamvggt,streamsplat2026}, predict Gaussians on the fly from unposed frames~\cite{chen2026of3gs}, or condition each new prediction on a rendering of the accumulated
scene~\cite{cheng2026recosplat}. SLAM methods~\cite{cadena2016slam,teed2021droid,matsuki2024gaussian,keetha2024splatam} estimate
the camera poses jointly with a map. Our updater focuses on revising Gaussians that earlier updates predicted wrongly where new views overlap them.

\section{Method}
\label{sec:method}

\begin{figure*}[t]
\centering
\includegraphics[width=\linewidth]{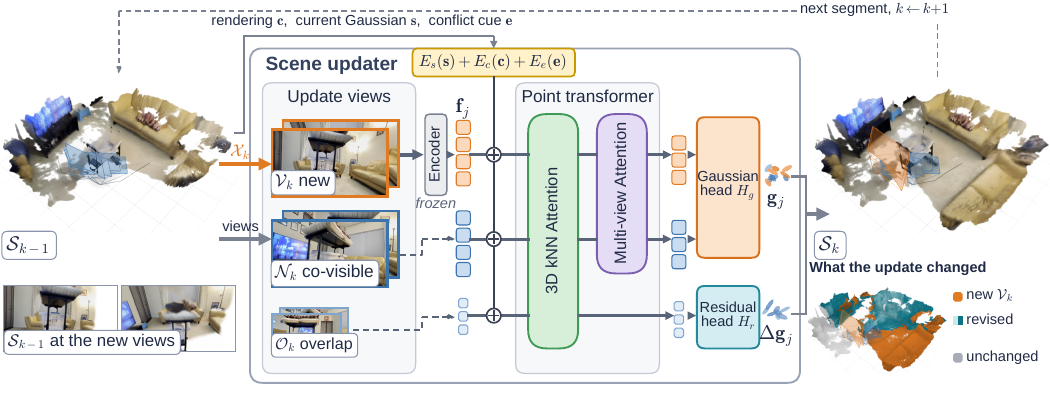}
\par\vspace{-4pt}
\caption{\textbf{The scene updater.} Each update predicts the new views $\V_k$ of a segment jointly with the parts of the scene that
they relate to, the earlier views $\N_k$ that observe them most and other earlier views $\Ov_k$ that partly overlap them. Every
pixel token carries its current Gaussian $\s$, a rendering $\cc$ of the rest of the scene and a conflict cue $\mathbf{e}$
(\cref{eq:tokens}), which lets the point transformer place the new views consistently with the scene and locate
what has to be revised. The Gaussian head $H_g$ predicts the Gaussians of $\V_k\cup\N_k$, and the residual head $H_r$ revises those
of $\Ov_k$, so that errors written earlier are revised as the route continues.}
\label{fig:updater}
\par\vspace{-6pt}
\end{figure*}

\subsection{Overview}
\label{sec:overview}

We follow the setting of explorable world models~\cite{sun2025worldplay,huang2025voyager,shen2026lyra2}. Starting from an image
$I_0$, the cameras of a route arrive over time, and the model generates the world autoregressively. The frames for each new set of cameras
form one segment, which is generated jointly and should agree with all earlier frames.

\paper (\cref{fig:overview}) consists of a generator $G$ and a feed-forward scene updater $U$ that share one 3D Gaussian scene
$\M$ as their memory, which is built online and can be viewed in 3D at any time. The scene
starts as a single-view reconstruction of $I_0$ with monocular depth~\cite{lin2025da3}. The context frames $\mathcal{C}_k$ of
segment $k$ are the frames generated just before it and earlier frames whose views overlap its cameras $\Pi_k$. For segment $k$,
the generator reads the current scene $\M_{k-1}$ to generate the frames $\mathcal{X}_k$, and the updater writes them into
the scene,
\begin{align}
\mathcal{X}_k &= G\big(\mathcal{C}_k,\,\Phi(\M_{k-1},\Pi_k),\,\Pi_k\big), \label{eq:loop_gen}\\
\M_k &= U\big(\M_{k-1},\,\mathcal{X}_k,\,\Pi_k\big), \label{eq:loop_update}
\end{align}
where $\Phi$ reads the scene at the new cameras as the condition of the generator. Since every segment is written as soon as it is generated, each $\M_k$ is the 3D output of the route so far.
We describe the updater in \cref{sec:updater}, the generator and its read of the scene in \cref{sec:generator}, and in
\cref{sec:training} how the generator is trained in this loop to take the layout of the world from the scene and to repair the
local errors of the scene.

\subsection{Scene updater}
\label{sec:updater}

We keep the scene as a set of views, one per keyframe, taken from the generated frames at a fixed interval.\label{sec:memory} Each
view $v$ holds the keyframe $I_v$, its camera $\pi_v$ and a grid $\G_v$ of pixel-aligned 3D Gaussians~\cite{kerbl20233dgs} in world
coordinates, and the Gaussians of all views are rendered together as one scene.

We write the keyframes of each new segment $\mathcal{X}_k$ into the scene $\M_{k-1}$ with a feed-forward scene updater, which
gives $\M_k$ (\cref{eq:loop_update}, \cref{fig:updater}). Unlike offline feed-forward reconstruction, which predicts the entire
scene at once, each update has to place the new views consistently with a scene that already exists and resolve where they
disagree with it about a surface. We therefore select the earlier views that the new views overlap, encode every pixel together
with what the scene holds there, relate all views with a point transformer and predict their Gaussians jointly with two heads.

\parhead{Update views.}
Each update takes the new views $\V_k$ of the segment together with the parts of the scene that they relate
to, namely the earlier views $\N_k$ that observe most of the new views' points and other earlier views $\Ov_k$ that partly
overlap them. These views are the update views, and all other views keep their Gaussians.

\parhead{Scene-conditioned tokens.}
We adopt the frozen encoder of ReSplat~\cite{xu2025resplat} to turn the new views into pixel-aligned 3D points and features $\f_j$ for each
pixel $j$, which are stored with each view. Since the encoder takes only the images, we add to each pixel token $\mathbf{q}_j$ the
Gaussian $\s_j$ that the scene holds at the pixel (zero for the new views), a rendering $\cc_j$ of the rest of the scene at the
view, and a conflict cue $\mathbf{e}_j$ that marks the pixel where other update views observe a surface behind its
point,
\begin{equation}
\mathbf{q}_j = \f_j + E_s(\s_j) + E_c(\cc_j) + E_e(\mathbf{e}_j),
\label{eq:tokens}
\end{equation}
with MLPs $E_s$, $E_c$ and $E_e$. The current Gaussian and the rendering let a view be predicted in agreement with the scene, and
the conflict cue locates what has to be revised.

\parhead{Joint prediction.}
We use a point transformer~\cite{zhao2021pt,xu2025resplat} to relate the tokens of all update views. A Gaussian head $H_g$
then predicts one Gaussian $\g_j$ per pixel of $\V_k\cup\N_k$ anew, and a residual head $H_r$ predicts residuals $\Delta\g_j$ for
the Gaussians of $\Ov_k$ that the update views observe (zero for the others),
\begin{equation}
\G_v \leftarrow
\begin{cases}
\{\g_j\}_{j\in v}, & v\in\V_k\cup\N_k,\\
\{\bar{\g}_j\oplus\Delta\g_j\}_{j\in v}, & v\in\Ov_k,\\
\G_v, & \text{otherwise},
\end{cases}
\label{eq:update}
\end{equation}
where $\oplus$ changes the opacity, scale and color of the Gaussian $\bar{\g}_j$ last predicted for pixel $j$ and keeps its
position and rotation. Predicting $\N_k$ anew together with the new views resolves conflicts in position, and the residuals on
$\Ov_k$ revise appearance and remove earlier Gaussians that float in front of an observed surface.

\parhead{Training.}
Each update changes the scene that later updates and the generator read. We therefore train the updater on multi-view video,
which we write update by update as during generation, and compare the scene after every update with frames that no update has used, with the loss
\begin{equation}
\mathcal{L} = \mathcal{L}_{\text{rec}} + \lambda\,\mathcal{L}_{\text{earlier}} + \mathcal{L}_{\text{next}},
\label{eq:updater_loss}
\end{equation}
where $\mathcal{L}_{\text{rec}}$ is the L1 and LPIPS~\cite{zhang2018lpips} error at held-out frames near the new and the earlier
views, $\mathcal{L}_{\text{earlier}}$ penalizes an increase of this error at the earlier views that an update changes, and
$\mathcal{L}_{\text{next}}$ is the L1 error at the frames of the next segment of the training video before
they are written, where the generator reads the scene next. The encoder, the point transformer and the Gaussian head $H_g$ are initialized from
ReSplat~\cite{xu2025resplat}.
\begin{figure*}[!t]
\centering
\includegraphics[width=\linewidth]{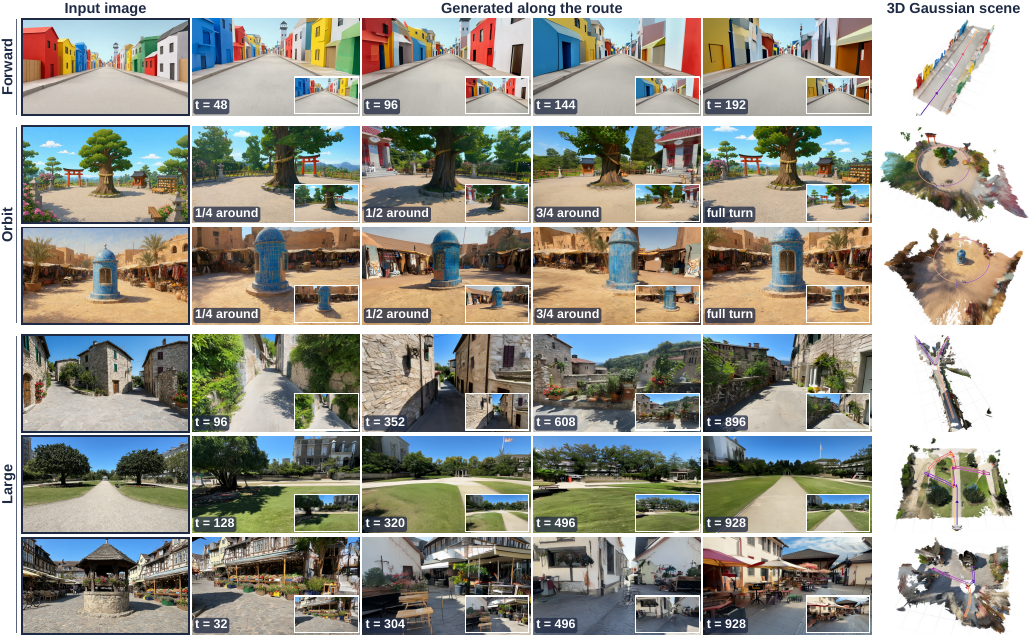}
\par\vspace{-4pt}
\caption{\textbf{Worlds from a single image}, on forward, orbit and large multi-branch routes. Rendered at the cameras of
the frames shown (insets), the final 3D Gaussian scene of \paper still matches frames generated long before the route ends.}
\label{fig:worlds}\label{fig:scene3d}
\par\vspace{-6pt}
\end{figure*}

\subsection{Scene-conditioned generator}
\label{sec:generator}

We build the generator $G$ of \cref{eq:loop_gen} on the latent video diffusion model Cosmos~3 Nano~\cite{nvidia2026cosmos3},
fine-tuned to generate the frames $\mathcal{X}_k$ of a segment from the context $\mathcal{C}_k$, the read
$\Phi(\M_{k-1},\Pi_k)$ and the cameras $\Pi_k$ (\cref{fig:overview}). The context holds four frames generated shortly before the
segment, which carry their motion and appearance into the new frames, and the two keyframes whose views overlap most
with $\Pi_k$, which show regions outside the recent frames.

\parhead{Reading the scene.}
At each camera $\pi_t\in\Pi_k$ of the segment, we read from $\M_{k-1}$ the surface that the new frame should show. We render the
depth $D_t$ and the opacity of the Gaussians, which give the surface point $\x_t(u)$ at each pixel $u$. Colors rendered from the
Gaussians are less detailed than those of the keyframes, and a generator conditioned on them would lose detail with every segment. Each
pixel therefore takes its color $\mathbf{a}_t(u)$ from the keyframe that observes its surface point from the closest direction,
\begin{equation}
\begin{aligned}
\mathbf{a}_t(u)&=I_{v^*}\big(\pi_{v^*}(\x_t(u))\big),\\
v^*&=\operatorname*{arg\,min}_{v\in\Omega_t(u)}\angle\big(\x_t(u)-\mathbf{o}_v,\;\x_t(u)-\mathbf{o}_t\big),
\end{aligned}
\label{eq:read}
\end{equation}
where $\pi_v(\x)$ is the pixel at which view $v$ sees $\x$, $\mathbf{o}$ denotes camera centers, and $\Omega_t(u)$ holds the
views whose rendered depth agrees with the point, that is, the views that observe it. The colors, the depth and a mask
$\mathbf{m}_t$ of the pixels that the scene covers with a surface and a valid color form the scene condition
$\boldsymbol{\phi}_t=(\mathbf{a}_t,D_t,\mathbf{m}_t)$, and the read $\Phi_k=\Phi(\M_{k-1},\Pi_k)$ collects the scene conditions of
all frames of the segment. Each pixel shows the front surface of the scene that the updater maintains, whereas per-frame point
clouds~\cite{ren2025gen3c,huang2025voyager} overlap where their depths disagree and let occluded
surfaces show through their gaps.

\parhead{Conditioning.}
The context frames differ from the new frames in time and viewpoint, whereas the scene condition is pixel-aligned with
them. We therefore encode both with the video VAE $\Enc$, the scene condition as three images with the depth mapped to
$1/(1+D_t)$. We place the context frames as clean latent frames before the segment and add the scene condition to the noisy latents $\mathbf{z}_\tau$ of the segment at noise level $\tau$, which gives the input $\mathbf{h}_\tau$ of the denoiser,
\begin{equation}
\mathbf{h}_\tau=\big[\,\Enc(\mathcal{C}_k),\;\mathbf{z}_\tau+P\big(\Enc(\Phi_k)\big)\,\big],
\label{eq:condition}
\end{equation}
where $[\cdot]$ concatenates latent frames in time and $P$ is a zero-initialized projection. As in Cosmos~3, camera action tokens and text tokens join the sequence, and the denoiser
$\mathbf{v}_\theta$ is trained as described in \cref{sec:training}.
\begin{table*}[!t]
\centering
\caption{\textbf{Long-range generation} on DL3DV and RealEstate10K. \paper and its student lead every column except the imaging
quality on RealEstate10K, with half the revisit LPIPS of the most consistent baseline on DL3DV. Camera errors are in translation
(\% of the outgoing path) and rotation (degrees). The best result of each column is in bold and the second best is underlined.}
\label{tab:main}
\par\vspace{-6pt}
\setlength{\tabcolsep}{2pt}
\footnotesize
\begin{tabular*}{\textwidth}{@{\extracolsep{\fill}} l cccccccc cccccccc}
\toprule
& \multicolumn{8}{c}{DL3DV (141 routes)} & \multicolumn{8}{c}{RealEstate10K (150 routes)} \\
\cmidrule(lr){2-9} \cmidrule(lr){10-17}
& \multicolumn{3}{c}{Revisit consistency} & Recon. & \multicolumn{2}{c}{Camera error} & \multicolumn{2}{c}{Realism} & \multicolumn{3}{c}{Revisit consistency} & Recon. & \multicolumn{2}{c}{Camera error} & \multicolumn{2}{c}{Realism} \\
\cmidrule(lr){2-4} \cmidrule(lr){5-5} \cmidrule(lr){6-7} \cmidrule(lr){8-9} \cmidrule(lr){10-12} \cmidrule(lr){13-13} \cmidrule(lr){14-15} \cmidrule(lr){16-17}
Method & PSNR$\uparrow$ & SSIM$\uparrow$ & LPIPS$\downarrow$ & LPIPS$\downarrow$ & Trans.$\downarrow$ & Rot.$\downarrow$ & FID$\downarrow$ & IQ$\uparrow$ & PSNR$\uparrow$ & SSIM$\uparrow$ & LPIPS$\downarrow$ & LPIPS$\downarrow$ & Trans.$\downarrow$ & Rot.$\downarrow$ & FID$\downarrow$ & IQ$\uparrow$ \\
\midrule
\emph{Real frames} & -- & -- & -- & 0.132 & 0.11 & 0.63 & -- & 71.1 & -- & -- & -- & 0.103 & 0.49 & 0.87 & -- & 63.8 \\
\midrule
\multicolumn{17}{l}{\emph{Context-based}} \\
HY-WorldPlay~\cite{sun2025worldplay} & 12.53 & 0.329 & 0.596 & 0.486 & 10.23 & 48.19 & 34.9 & 66.9 & 16.27 & 0.589 & 0.387 & 0.210 & 10.58 & 14.42 & 26.9 & 57.1 \\
SANA-WM~\cite{zhu2026sanawm} & 12.71 & 0.352 & 0.582 & 0.471 & 4.87 & 22.42 & 44.6 & 55.0 & 15.72 & 0.536 & 0.387 & 0.152 & 3.25 & 2.71 & 30.8 & 53.7 \\
LingBot-World 2.0~\cite{robbyant2026lingbot2} & 10.47 & 0.312 & 0.626 & 0.403 & 6.68 & 34.55 & 24.8 & \underline{68.0} & 12.85 & 0.437 & 0.520 & 0.165 & 7.15 & 10.00 & 21.4 & \textbf{64.2} \\
WorldCrafter~\cite{yu2026worldcrafter} & 16.07 & 0.490 & 0.379 & 0.332 & 1.78 & 11.18 & 23.3 & 63.7 & 21.93 & 0.763 & 0.160 & 0.099 & 1.60 & 2.34 & 23.6 & 58.8 \\
\multicolumn{17}{l}{\emph{3D memory}} \\
GEN3C~\cite{ren2025gen3c} & 13.67 & 0.497 & 0.534 & 0.310 & 3.13 & 10.55 & 39.8 & 45.5 & 18.70 & 0.721 & 0.298 & 0.100 & 1.90 & 1.48 & 18.6 & 48.7 \\
SPMem~\cite{wu2025spmem} & 12.20 & 0.423 & 0.629 & 0.455 & 11.44 & 48.95 & 98.5 & 42.6 & 14.49 & 0.561 & 0.541 & 0.196 & 17.94 & 13.22 & 45.7 & 43.1 \\
Spatia~\cite{zhao2026spatia} & 14.66 & 0.422 & 0.589 & 0.473 & 10.21 & 50.43 & 60.8 & 54.4 & 17.65 & 0.625 & 0.354 & 0.172 & 4.64 & 4.24 & 21.6 & 53.5 \\
Lyra 2.0~\cite{shen2026lyra2} & 13.55 & 0.435 & 0.553 & 0.318 & 3.56 & 15.47 & \underline{19.6} & 59.1 & 19.88 & 0.764 & 0.215 & 0.082 & 1.65 & 1.60 & 18.9 & 57.0 \\
Matrix-Game 3.5~\cite{liu2026matrixgame35} & 15.10 & 0.470 & 0.539 & 0.348 & 4.09 & 8.09 & 40.6 & 55.2 & 20.20 & 0.714 & 0.288 & 0.117 & 2.34 & 1.52 & 25.3 & 57.6 \\
\midrule
\paper (ours) & \underline{23.58} & \textbf{0.765} & \underline{0.190} & \underline{0.192} & \underline{0.41} & \underline{2.04} & \textbf{16.5} & \textbf{69.1} & \underline{28.32} & \underline{0.917} & \underline{0.097} & \underline{0.081} & \underline{0.64} & \underline{1.13} & \textbf{14.8} & 61.4 \\
\paper, 4-step student & \textbf{24.26} & \underline{0.763} & \textbf{0.184} & \textbf{0.186} & \textbf{0.35} & \textbf{1.53} & 20.8 & 67.2 & \textbf{28.91} & \textbf{0.921} & \textbf{0.084} & \textbf{0.069} & \textbf{0.51} & \textbf{0.92} & \underline{15.0} & \underline{61.7} \\
\bottomrule
\end{tabular*}
\par\vspace{-8pt}
\end{table*}

\begin{figure*}[!t]
\centering
\includegraphics[width=\linewidth]{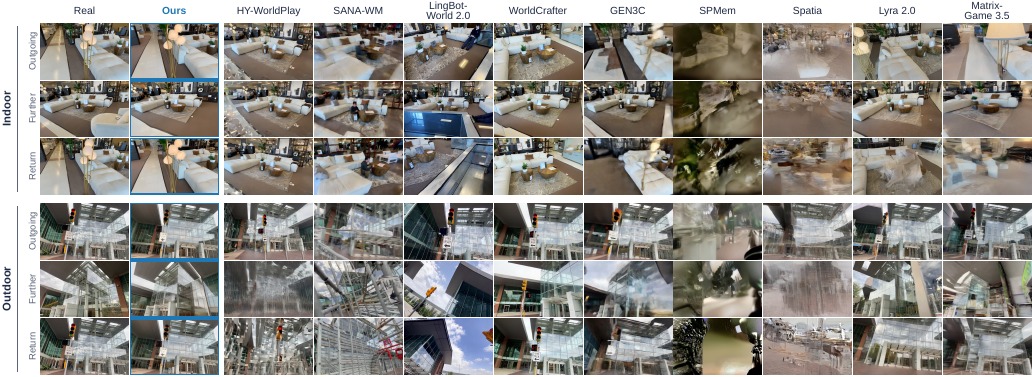}
\par\vspace{-4pt}
\caption{\textbf{Long routes and revisits} on DL3DV, indoors and outdoors. On the return, \paper shows the place as it generated it
on the way out, whereas the baselines generate it anew, drift from the cameras or render the artifacts of their memory. Return
frames are at the cameras of the outgoing frames for the comparisons.}
\label{fig:qualitative}
\par\vspace{-6pt}
\end{figure*}

\subsection{Training the generator in the loop}
\label{sec:training}

In the loop, the scene condition carries the local errors of the scene and the context frames drift away from it. A generator
trained only on real video reproduces both and passes them on to later segments. We therefore train the generator on samples
whose conditions contain such errors, so that it learns to repair them and to follow the scene. The objective is the flow-matching loss of Cosmos~3~\cite{nvidia2026cosmos3},
\begin{equation}
\mathcal{L}_G=\mathbb{E}_{(\mathbf{z},\mathbf{y})\sim p_{\text{loop}},\,\tau,\,\boldsymbol{\epsilon}}\big\|\mathbf{v}_\theta(\mathbf{z}_\tau,\tau;\mathbf{y})-(\boldsymbol{\epsilon}-\mathbf{z})\big\|_2^2,
\label{eq:gen_loss}
\end{equation}
where $\mathbf{z}_\tau=(1-\tau)\,\mathbf{z}+\tau\,\boldsymbol{\epsilon}$ is the target $\mathbf{z}$ at noise level $\tau$,
$\mathbf{y}$ collects the conditions of \cref{eq:loop_gen}, and $p_{\text{loop}}$ mixes two kinds of samples. Both take the real
frames $\bar{\mathcal{X}}_k$ of segment $k$ as the target, $\mathbf{z}=\Enc(\bar{\mathcal{X}}_k)$, and read the scene
$\hat{\M}_{k-1}$ that the trained updater writes from the real frames before the segment, $\hat{\Phi}_k=\Phi(\hat{\M}_{k-1},\Pi_k)$.
They differ in where the errors come from, degradations $R$ and $A$ or the context $\tilde{\mathcal{C}}_k$ of a rollout, as described
below,
\begin{equation}
\mathbf{y}_{\text{deg}}=\big(A(\bar{\mathcal{C}}_k),\,R(\hat{\Phi}_k),\,\Pi_k\big),\qquad
\mathbf{y}_{\text{roll}}=\big(\tilde{\mathcal{C}}_k,\,\hat{\Phi}_k,\,\Pi_k\big).
\label{eq:samples}
\end{equation}

\parhead{Degraded conditions for local errors.}
The degradation $R$ empties regions of the scene condition or
replaces them with conflicting content that the mask still marks as covered, and $A$ gives the real context frames
$\bar{\mathcal{C}}_k$ the artifacts of generated frames by noising them and denoising them in one step with the current
model~\cite{shen2026lyra2}. On these samples, the generator learns to complete the
emptied regions and to repair the conflicting ones, and not to carry the artifacts of its context
into the new frames.

\parhead{Rollouts for drift.}
Drift accumulates over many segments, which a local degradation does not reproduce. The second kind therefore comes from closed-loop
rollouts, in which we run the current generator with the updater along the camera paths of training scenes, and
$\tilde{\mathcal{C}}_k$ is the context of segment $k$ in the rollout. Since the scene comes from the real frames, only the
scene condition agrees with the target, and the loss is lowest when the generator takes the layout from the scene instead of continuing
the drift of its context. As in DAgger~\cite{ross2011dagger}, we regenerate the rollouts periodically with the current generator.

\parhead{Inference.}\label{sec:inference}
We sample each segment with classifier-free guidance~\cite{ho2022cfg} on the scene condition. For faster sampling, we distill the
guided model into a four-step student with phased consistency distillation~\cite{wang2024pcm}.

\section{Experiments}
\label{sec:experiments}

\subsection{Setup}
\label{sec:setup}

\parhead{Datasets and benchmarks.}
We train the generator and the updater on DL3DV~\cite{ling2024dl3dv} and RealEstate10K~\cite{zhou2018stereo}, without the benchmark
scenes. Long-range generation is evaluated on the 141 scenes of the DL3DV benchmark and on 150 RealEstate10K test clips, with routes
of 481 and 225 frames that follow the real cameras and return to the input view. Loop closure is evaluated on 31 DL3DV orbits
that complete a full turn and continue past their start, and generalization on eight Mip-NeRF 360~\cite{barron2022mipnerf360} and
two Tanks and Temples~\cite{knapitsch2017tanks} scenes. The updater is also evaluated for online reconstruction on real
video from DL3DV, RealEstate10K and Mip-NeRF 360 and on the orbit videos of \paper.

\parhead{Metrics.}
Revisit consistency~\cite{wu2025spmem,sun2025worldplay} is the PSNR,
SSIM~\cite{wang2004ssim} and LPIPS~\cite{zhang2018lpips} between each return frame and the outgoing frame at the same camera. The
reconstruction error (\mbox{Recon.}) measures the 3D consistency of the outgoing video. We fit a 3D Gaussian scene to every fourth
outgoing frame at the commanded cameras and take the LPIPS between its renderings and the other outgoing frames. The loop-closure
error (Closure) on the orbits is computed in the same way, with the scene fitted to the frames of the full turn and the LPIPS taken
at the later frames, whose cameras differ from those of the turn. The camera error compares, over the whole route, the poses that
Depth Anything~3 (DA3)~\cite{lin2025da3} recovers from the generated video with the commanded cameras, in translation by the
absolute trajectory error~\cite{sturm2012tum} and in rotation as in CameraCtrl~\cite{he2024cameractrl}, averaged over the frames.
Realism is measured on the outgoing frames by the FID~\cite{heusel2017fid} against the real frames and by the imaging quality (IQ)
of VBench~\cite{huang2024vbench,ke2021musiq}.

\parhead{Baselines and implementation.}
\label{sec:impl}
We compare with nine recent world models, four context-based
methods~\cite{sun2025worldplay,zhu2026sanawm,robbyant2026lingbot2,yu2026worldcrafter} and five with a 3D
memory~\cite{ren2025gen3c,wu2025spmem,zhao2026spatia,shen2026lyra2,liu2026matrixgame35}. All baselines run with their released weights on the same routes (settings in the supplemental material). For loop closure,
displaced returns and out-of-domain scenes (\cref{sec:main}), we use the four baselines with the lowest revisit LPIPS on DL3DV, and
the supplemental material reports loop closure for all baselines. The generator has 7.0B fine-tuned
parameters, and the updater has 98M trainable parameters.
\label{sec:runtime}On one H100, a 32-frame segment takes 10.8\,s, including 0.9\,s for the update, and 4.4\,s with
the four-step student (7 fps), which every table reports next to the full model.

\subsection{Qualitative results}
\label{sec:qualitative}\label{sec:worlds}

We first show worlds that \paper generates from single images, photorealistic or stylized (\cref{fig:worlds}). Along forward
routes, \paper keeps adding new content that is consistent with the input image and with the frames before it. Orbits around a
central object yield complete 360\textdegree{} scenes, and after a full turn the generated view matches the input image. For large
worlds, we generate more than 900 frames that remain sharp and coherent to the end.

\subsection{Long-range generation}
\label{sec:main}

We compare \paper with both kinds of memory from \cref{sec:intro} on the same routes (\cref{tab:main}). Context-based models keep
the image quality of their backbones but generate revisited places anew, while 3D memories lose image quality without revisiting
more consistently. By letting the generator read one scene that the updater keeps revising, we obtain the lowest FID and, on DL3DV, half the
revisit LPIPS of the best baseline. Along the route, our videos also fit one 3D scene best and, on DL3DV, have about a quarter of
the camera error of the best baselines. Our four-step student is slightly more consistent than the full model in under half the time, but has a higher FID, likely because its samples vary less and have slightly less high-frequency detail.

We show a qualitative comparison in \cref{fig:qualitative}. The baselines generate the returned place anew, drift from the cameras or render the artifacts of their
memory, whereas \paper shows it as it was generated on the way out.

\begin{table}[t]
\centering
\caption{\textbf{Loop closure} on the 31 DL3DV orbit routes. \paper and its student lead every column.}
\label{tab:orbit}
\par\vspace{-6pt}
\footnotesize
\renewcommand{\arraystretch}{0.9}
\setlength{\tabcolsep}{3pt}
\begin{tabular}{l ccc cc}
\toprule
& \multicolumn{3}{c}{Closure} & \multicolumn{2}{c}{Realism} \\
\cmidrule(lr){2-4} \cmidrule(lr){5-6}
Method & PSNR$\uparrow$ & SSIM$\uparrow$ & LPIPS$\downarrow$ & FID$\downarrow$ & IQ$\uparrow$ \\
\midrule
\emph{Real frames} & 20.44 & 0.718 & 0.275 & -- & 71.3 \\
\midrule
WorldCrafter~\cite{yu2026worldcrafter} & 14.60 & 0.500 & 0.542 & 51.1 & 61.3 \\
GEN3C~\cite{ren2025gen3c} & 13.19 & 0.529 & 0.587 & 70.9 & 42.7 \\
Lyra 2.0~\cite{shen2026lyra2} & 12.65 & 0.490 & 0.632 & 50.6 & 57.7 \\
Matrix-Game 3.5~\cite{liu2026matrixgame35} & 15.10 & 0.541 & 0.567 & 76.1 & 54.6 \\
\midrule
\paper (ours) & 18.56 & 0.640 & 0.374 & \textbf{36.7} & \textbf{68.5} \\
\paper, 4-step student & \textbf{19.28} & \textbf{0.653} & \textbf{0.365} & 42.6 & 66.1 \\
\bottomrule
\end{tabular}
\par\vspace{-6pt}
\end{table}

\begin{table}[t]
\centering
\caption{\textbf{Out-of-domain scenes} from Mip-NeRF 360 and Tanks and Temples. \paper keeps half the revisit LPIPS of the baselines
and has the highest imaging quality.}
\label{tab:ood}
\par\vspace{-6pt}
\footnotesize
\renewcommand{\arraystretch}{0.9}
\setlength{\tabcolsep}{3pt}
\begin{tabular}{l ccc cc}
\toprule
& \multicolumn{3}{c}{Revisit consistency} & \multicolumn{2}{c}{Realism} \\
\cmidrule(lr){2-4} \cmidrule(lr){5-6}
Method & PSNR$\uparrow$ & SSIM$\uparrow$ & LPIPS$\downarrow$ & FID$\downarrow$ & IQ$\uparrow$ \\
\midrule
\emph{Real frames} & -- & -- & -- & -- & 72.5 \\
\midrule
WorldCrafter~\cite{yu2026worldcrafter} & 16.43 & 0.451 & 0.363 & 99.4 & 60.5 \\
GEN3C~\cite{ren2025gen3c} & 17.20 & 0.569 & 0.421 & 99.5 & 50.7 \\
Lyra 2.0~\cite{shen2026lyra2} & 17.46 & 0.520 & 0.356 & 88.6 & 60.7 \\
Matrix-Game 3.5~\cite{liu2026matrixgame35} & 15.82 & 0.405 & 0.463 & 110.7 & 58.9 \\
\midrule
\paper (ours) & 23.64 & \textbf{0.710} & \textbf{0.175} & \textbf{87.7} & \textbf{67.1} \\
\paper, 4-step student & \textbf{23.92} & 0.682 & 0.178 & 89.4 & 66.7 \\
\bottomrule
\end{tabular}
\par\vspace{-6pt}
\end{table}

\parhead{Loop closure and displaced returns.}
On the orbits, which continue past their start after a full turn, \paper and its student close the loop most consistently, with a
loop-closure LPIPS of 0.37 against 0.54 for the best baseline (\cref{tab:orbit}). We also displace the return paths sideways by a
tenth of the scene depth, so that no frame was generated at the return cameras, and compare the return frames with a 3D Gaussian
scene fitted to the outgoing frames. There, \paper has an LPIPS of 0.24 against at least 0.41 for the baselines (full results in the
supplemental material).

\parhead{Out-of-domain scenes.}
Mip-NeRF 360~\cite{barron2022mipnerf360} and Tanks and Temples~\cite{knapitsch2017tanks} are captured around a scene, and
neither our generator nor the updater is trained on them. \paper keeps its revisit consistency there (\cref{tab:ood}), with an LPIPS
of 0.175 against 0.356 for the most consistent baseline, and has the highest imaging quality.

\begin{table}[t]
\centering
\caption{\textbf{Online reconstruction from video.} The \paper updater is most accurate on every set. Generated, 31 orbit
videos of \paper. $^\dagger$Offline, run per update with the Gaussians appended.}
\label{tab:online}
\par\vspace{-7pt}
\footnotesize
\setlength{\tabcolsep}{3pt}
\resizebox{\linewidth}{!}{%
\begin{tabular}{l cc cc cc cc}
\toprule
& \multicolumn{2}{c}{DL3DV} & \multicolumn{2}{c}{RealEstate10K} & \multicolumn{2}{c}{Mip-NeRF 360} & \multicolumn{2}{c}{Generated} \\
\cmidrule(lr){2-3} \cmidrule(lr){4-5} \cmidrule(lr){6-7} \cmidrule(lr){8-9}
Method & PSNR$\uparrow$ & LPIPS$\downarrow$ & PSNR$\uparrow$ & LPIPS$\downarrow$ & PSNR$\uparrow$ & LPIPS$\downarrow$ & PSNR$\uparrow$ & LPIPS$\downarrow$ \\
\midrule
ReSplat$^\dagger$~\cite{xu2025resplat} & 13.34 & 0.673 & 17.35 & 0.423 & 12.71 & 0.785 & 13.67 & 0.657 \\
FreeSplat~\cite{wang2024freesplat} & 15.32 & 0.563 & 18.15 & 0.375 & 14.04 & 0.671 & 14.75 & 0.591 \\
ReCoSplat~\cite{cheng2026recosplat} & 21.83 & 0.343 & 25.31 & 0.175 & 20.51 & 0.484 & 21.82 & 0.340 \\
OF$^3$GS~\cite{chen2026of3gs} & 14.76 & 0.631 & 15.88 & 0.476 & 14.99 & 0.685 & 15.19 & 0.598 \\
\midrule
\paper updater & \textbf{23.89} & \textbf{0.225} & \textbf{27.06} & \textbf{0.160} & \textbf{21.48} & \textbf{0.391} & \textbf{23.02} & \textbf{0.288} \\
\bottomrule
\end{tabular}}
\par\vspace{-6pt}
\end{table}

\subsection{Online reconstruction}
\label{sec:online}

To evaluate the updater alone, we write every fourth frame of a
video into the scene in order and evaluate the reconstruction at held-out frames (\cref{tab:online}). The updater has the highest PSNR and the
lowest LPIPS on all three datasets and on the videos that \paper generates, with an LPIPS of 0.225 against 0.343 for the strongest
baseline, ReCoSplat~\cite{cheng2026recosplat}, on DL3DV. It also keeps the textures and thin structures that ReCoSplat
blurs or doubles, on real video as well as on a video that \paper generated from a single image (qualitative comparisons in the supplemental material).

\subsection{Ablation studies}
\label{sec:ablations}

\begin{figure}[!t]
\centering
\includegraphics[width=\linewidth]{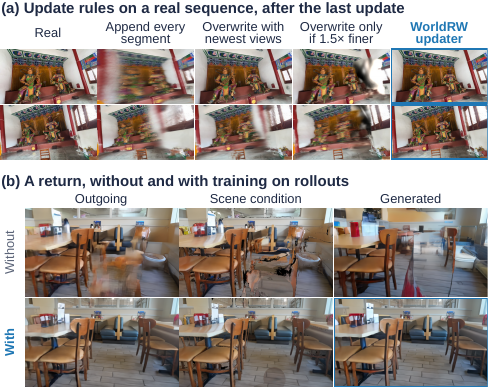}
\par\vspace{-4pt}
\caption{\textbf{What each component fixes.} (a) At held-out frames, fixed rules leave smeared or missing content. (b) A return in
each generator's loop. Without training on rollouts, the scene condition has earlier artifacts and the return departs from it. With
it, the condition is much cleaner and the generator removes the rest.}
\label{fig:ablation_qual}
\par\vspace{-8pt}
\end{figure}

\begin{table}[t]
\centering
\caption{\textbf{Scene update ablations} on the outgoing half of the DL3DV routes, with the same generator. The \paper updater fits held-out generated
frames best, with the lowest camera errors.}
\label{tab:abl_update}
\par\vspace{-8pt}
\footnotesize
\renewcommand{\arraystretch}{0.85}
\setlength{\tabcolsep}{3.5pt}
\begin{tabular}{l cc cc}
\toprule
& \multicolumn{2}{c}{Rendering} & \multicolumn{2}{c}{Camera error} \\
\cmidrule(lr){2-3} \cmidrule(lr){4-5}
Update & PSNR$\uparrow$ & LPIPS$\downarrow$ & Trans.$\downarrow$ & Rot.$\downarrow$ \\
\midrule
Append every segment & 14.73 & 0.564 & 1.15 & 4.52 \\
Fill holes only & 17.78 & 0.453 & 0.66 & 2.55 \\
Overwrite with newest views & 16.21 & 0.504 & 0.70 & 2.87 \\
Overwrite only if $1.5{\times}$ finer & 17.57 & 0.440 & 0.50 & 2.34 \\
\midrule
ReCoSplat~\cite{cheng2026recosplat} as the updater & 18.80 & 0.422 & 0.55 & 2.46 \\
\midrule
\paper updater & \textbf{22.22} & \textbf{0.304} & \textbf{0.41} & \textbf{1.90} \\
\bottomrule
\end{tabular}
\par\vspace{-7pt}
\end{table}

\parhead{\paper updater vs.\ alternatives.}
We replace our updater with fixed rules that append each segment, keep earlier content or let newer views replace it, and with
ReCoSplat~\cite{cheng2026recosplat}, the strongest online reconstruction method of \cref{tab:online} (\cref{tab:abl_update}). All of
them produce a worse scene at held-out frames (at most 18.8\,dB against 22.2\,dB), and the rules also make the generated videos
follow the cameras less accurately, so a better write also improves the generation. On real video, where no
generator is involved, the rules also leave smeared or missing content (\cref{fig:ablation_qual}a; per-rule results in the
supplemental material).

\begin{table}[t]
\centering
\caption{\textbf{Generator ablations} on the DL3DV routes. Consistent revisits need both the scene condition and training on
rollouts.}
\label{tab:abl_gen}
\par\vspace{-8pt}
\footnotesize
\renewcommand{\arraystretch}{0.85}
\setlength{\tabcolsep}{2pt}
\resizebox{\linewidth}{!}{%
\begin{tabular}{l ccc c cc cc}
\toprule
& \multicolumn{3}{c}{Revisit consistency} & Recon. & \multicolumn{2}{c}{Camera error} & \multicolumn{2}{c}{Realism} \\
\cmidrule(lr){2-4} \cmidrule(lr){5-5} \cmidrule(lr){6-7} \cmidrule(lr){8-9}
Generator & PSNR$\uparrow$ & SSIM$\uparrow$ & LPIPS$\downarrow$ & LPIPS$\downarrow$ & Trans.$\downarrow$ & Rot.$\downarrow$ & FID$\downarrow$ & IQ$\uparrow$ \\
\midrule
\emph{Real frames} & -- & -- & -- & 0.132 & 0.11 & 0.63 & -- & 71.1 \\
\midrule
w/o scene condition & 12.72 & 0.374 & 0.608 & 0.358 & 6.77 & 26.62 & 24.2 & 65.7 \\
w/o training on rollouts & 19.45 & 0.650 & 0.288 & 0.198 & 0.52 & 2.69 & 18.9 & 68.8 \\
\midrule
\paper (ours) & \textbf{23.58} & \textbf{0.765} & \textbf{0.190} & \textbf{0.192} & \textbf{0.41} & \textbf{2.04} & \textbf{16.5} & \textbf{69.1} \\
\bottomrule
\end{tabular}}
\par\vspace{-9pt}
\end{table}

\parhead{Scene condition and rollouts.}
Removing the scene condition triples the revisit LPIPS, even though the context still holds the overlapping keyframes
(\cref{tab:abl_gen}), and training without rollouts raises it by about half, with frames that often depart from the scene
(\cref{fig:ablation_qual}b). To see what the generator takes from each input, we shift one input at a time by about 30 pixels
and measure how much of the shift the generated frames follow (results in the supplemental material). They follow a shift of the
whole scene condition almost fully, ignore a shift of the recent context frames and follow only a fifth of a shift confined to the
most recently updated part. The generator thus takes the layout from the
scene as a whole instead of copying a part that disagrees with the rest.

\section{Conclusion}
\label{sec:conclusion}

We presented \paper, a long-range world generation framework that reads and writes one online 3D Gaussian scene as its memory and uses
this scene as its 3D output. Its updater revises the earlier content that new views overlap instead of appending to it, and its
generator, trained in a closed loop, takes the layout from the scene while repairing its local errors. Together, they let \paper
generate more consistent and realistic worlds than recent world models, on both benchmarks and on out-of-domain scenes, with a 3D
output that is available at any time during generation.

{\fontsize{9}{10.35}\selectfont
\bibliographystyle{plainnat}
\bibliography{main}
}
\clearpage
\twocolumn[{\centering\Large\bfseries WorldRW\\[3pt]\large Supplementary Material\par\vspace{14pt}}]
\appendix
\setcounter{figure}{0}\setcounter{table}{0}
\renewcommand{\thefigure}{S\arabic{figure}}
\renewcommand{\thetable}{S\arabic{table}}
\renewcommand{\theHfigure}{supp.\arabic{figure}}
\renewcommand{\theHtable}{supp.\arabic{table}}
\noindent We report additional results in \cref{sec:supp_results}, scene size and runtime in \cref{sec:supp_storage}, and limitations and future work in \cref{sec:supp_limitations}. \Cref{sec:supp_details} describes the evaluation protocol.

\section{Additional results}
\label{sec:supp_results}
\subsection{Long-range generation}
\label{sec:supp_longrange}
\begin{table}[!t]
\centering
\caption{\textbf{Loop closure with all baselines} on the 31 DL3DV orbit routes. \paper and its student lead every column among the generated videos. Closure is the error
of the frames after the full turn against a 3D Gaussian scene fitted to the frames of the turn. Bold marks the best result of each column.}
\label{tab:orbit_full}
\footnotesize
\setlength{\tabcolsep}{3pt}
\begin{tabular}{l ccc cc}
\toprule
& \multicolumn{3}{c}{Closure} & \multicolumn{2}{c}{Realism} \\
\cmidrule(lr){2-4} \cmidrule(lr){5-6}
Method & PSNR$\uparrow$ & SSIM$\uparrow$ & LPIPS$\downarrow$ & FID$\downarrow$ & IQ$\uparrow$ \\
\midrule
\emph{Real frames} & 20.44 & 0.718 & 0.275 & -- & 71.3 \\
\midrule
\multicolumn{6}{l}{\emph{Context-based}} \\
HY-WorldPlay~\cite{sun2025worldplay} & 12.50 & 0.400 & 0.666 & 83.2 & 66.6 \\
SANA-WM~\cite{zhu2026sanawm} & 13.04 & 0.440 & 0.639 & 81.4 & 53.1 \\
LingBot-World 2.0~\cite{robbyant2026lingbot2} & 10.43 & 0.349 & 0.661 & 59.5 & 66.2 \\
WorldCrafter~\cite{yu2026worldcrafter} & 14.60 & 0.500 & 0.542 & 51.1 & 61.3 \\
\multicolumn{6}{l}{\emph{3D memory}} \\
GEN3C~\cite{ren2025gen3c} & 13.19 & 0.529 & 0.587 & 70.9 & 42.7 \\
SPMem~\cite{wu2025spmem} & 12.21 & 0.512 & 0.679 & 161.9 & 42.0 \\
Spatia~\cite{zhao2026spatia} & 15.50 & 0.536 & 0.617 & 108.9 & 53.9 \\
Lyra 2.0~\cite{shen2026lyra2} & 12.65 & 0.490 & 0.632 & 50.6 & 57.7 \\
Matrix-Game 3.5~\cite{liu2026matrixgame35} & 15.10 & 0.541 & 0.567 & 76.1 & 54.6 \\
\midrule
\paper (ours) & 18.56 & 0.640 & 0.374 & \textbf{36.7} & \textbf{68.5} \\
\paper, 4-step student & \textbf{19.28} & \textbf{0.653} & \textbf{0.365} & 42.6 & 66.1 \\
\bottomrule
\end{tabular}
\end{table}

\parhead{Loop closure.}
We extend the loop-closure comparison of the main paper to all nine baselines (\cref{tab:orbit_full}). The lowest
loop-closure LPIPS among them remains 0.542, against 0.374 for \paper and 0.365 for its student.

\begin{table}[!t]
\centering
\caption{\textbf{Displaced returns} on the 141 DL3DV routes, with the return cameras moved sideways by a tenth of the scene depth. \paper
leads every column. The return frames of each method are compared with a 3D Gaussian scene fitted to its outgoing frames.}
\label{tab:displaced}
\footnotesize
\setlength{\tabcolsep}{3pt}
\begin{tabular}{l ccc cc}
\toprule
& \multicolumn{3}{c}{Displaced return} & \multicolumn{2}{c}{Camera error} \\
\cmidrule(lr){2-4} \cmidrule(lr){5-6}
Method & PSNR$\uparrow$ & SSIM$\uparrow$ & LPIPS$\downarrow$ & Trans.$\downarrow$ & Rot.$\downarrow$ \\
\midrule
WorldCrafter~\cite{yu2026worldcrafter} & 16.54 & 0.517 & 0.406 & 1.78 & 11.03 \\
GEN3C~\cite{ren2025gen3c} & 13.75 & 0.520 & 0.536 & 3.05 & 10.32 \\
Lyra 2.0~\cite{shen2026lyra2} & 13.85 & 0.474 & 0.556 & 3.48 & 15.22 \\
Matrix-Game 3.5~\cite{liu2026matrixgame35} & 15.17 & 0.514 & 0.550 & 3.87 & 8.50 \\
\midrule
\paper (ours) & \textbf{21.92} & \textbf{0.731} & \textbf{0.241} & \textbf{0.40} & \textbf{2.06} \\
\bottomrule
\end{tabular}
\end{table}

\parhead{Displaced returns.}
We move each return camera of the 141 DL3DV routes sideways from the outgoing camera that it retraces, by a tenth of the median depth of the input image,
without rotation and toward the side with more free space so that the cameras stay clear of the scene. Since no outgoing frame is generated at the
displaced cameras, we fit a 3D Gaussian scene to the outgoing frames of each method as for Recon. and compare it with its return
frames (\cref{tab:displaced}). \paper has the lowest LPIPS and follows the displaced cameras as accurately as the
original ones.

\begin{table*}[!t]
\centering
\caption{\textbf{Results by distance along the route} on the routes of the main comparison. \paper and its student lead every column. FID per
third of the outgoing pass, from the input image to the far end, and revisit LPIPS per third of the return, from the places
generated last to those generated first.}
\label{tab:distance}
\setlength{\tabcolsep}{3pt}
\footnotesize
\begin{tabular*}{\textwidth}{@{\extracolsep{\fill}} l ccc ccc ccc ccc}
\toprule
& \multicolumn{6}{c}{DL3DV (141 routes)} & \multicolumn{6}{c}{RealEstate10K (150 routes)} \\
\cmidrule(lr){2-7} \cmidrule(lr){8-13}
& \multicolumn{3}{c}{FID$\downarrow$, outgoing} & \multicolumn{3}{c}{Revisit LPIPS$\downarrow$} & \multicolumn{3}{c}{FID$\downarrow$, outgoing} & \multicolumn{3}{c}{Revisit LPIPS$\downarrow$} \\
\cmidrule(lr){2-4} \cmidrule(lr){5-7} \cmidrule(lr){8-10} \cmidrule(lr){11-13}
Method & near & middle & far & recent & middle & oldest & near & middle & far & recent & middle & oldest \\
\midrule
\multicolumn{13}{l}{\emph{Context-based}} \\
HY-WorldPlay~\cite{sun2025worldplay} & 38.2 & 58.7 & 60.9 & 0.520 & 0.621 & 0.647 & 24.1 & 45.5 & 52.8 & 0.292 & 0.400 & 0.441 \\
SANA-WM~\cite{zhu2026sanawm} & 50.7 & 62.1 & 65.2 & 0.557 & 0.601 & 0.587 & 30.2 & 45.6 & 54.3 & 0.340 & 0.403 & 0.407 \\
LingBot-World 2.0~\cite{robbyant2026lingbot2} & 28.7 & 43.7 & 47.2 & 0.547 & 0.653 & 0.678 & 16.5 & 34.8 & 46.1 & 0.337 & 0.539 & 0.628 \\
WorldCrafter~\cite{yu2026worldcrafter} & 29.5 & 41.6 & 39.3 & 0.366 & 0.393 & 0.379 & 21.8 & 39.6 & 46.8 & 0.127 & 0.174 & 0.174 \\
\multicolumn{13}{l}{\emph{3D memory}} \\
GEN3C~\cite{ren2025gen3c} & 36.6 & 57.1 & 65.1 & 0.515 & 0.572 & 0.516 & 15.8 & 30.4 & 37.4 & 0.265 & 0.371 & 0.271 \\
SPMem~\cite{wu2025spmem} & 61.0 & 131.5 & 172.5 & 0.509 & 0.644 & 0.734 & 23.4 & 52.7 & 95.0 & 0.358 & 0.544 & 0.661 \\
Spatia~\cite{zhao2026spatia} & 41.4 & 79.4 & 119.0 & 0.561 & 0.599 & 0.608 & 16.5 & 31.9 & 48.6 & 0.444 & 0.357 & 0.291 \\
Lyra 2.0~\cite{shen2026lyra2} & 23.3 & 35.4 & 36.5 & 0.505 & 0.570 & 0.585 & 15.7 & 29.5 & 38.5 & 0.101 & 0.218 & 0.290 \\
Matrix-Game 3.5~\cite{liu2026matrixgame35} & 36.5 & 60.6 & 69.7 & 0.489 & 0.559 & 0.568 & 20.7 & 40.0 & 47.6 & 0.173 & 0.254 & 0.387 \\
\midrule
\paper (ours) & \textbf{20.7} & \textbf{31.3} & \textbf{29.9} & 0.183 & 0.194 & \textbf{0.192} & \textbf{10.8} & \textbf{24.2} & 34.4 & 0.082 & 0.095 & 0.108 \\
\paper, 4-step student & 23.0 & 37.1 & 36.9 & \textbf{0.170} & \textbf{0.189} & \textbf{0.192} & 11.5 & 24.6 & \textbf{33.5} & \textbf{0.071} & \textbf{0.084} & \textbf{0.094} \\
\bottomrule
\end{tabular*}
\end{table*}

\parhead{Results by distance.}
On DL3DV, \paper has the lowest FID at every distance and keeps its revisit consistency when the route returns to the places it
generated first, 0.192 against 0.183 for the places generated last (\cref{tab:distance}). The revisit consistency of most baselines
degrades with the time since a place was generated, for example from 0.505 to 0.585 for Lyra~2.0.

\begin{table*}[!t]
\centering
\caption{\textbf{Few-step and 50-step models of two baselines} on the routes of the main comparison. The few-step versions that the main
comparison uses are more consistent on revisits than the models that sample 50 steps per call.}
\label{tab:fullmodels}
\setlength{\tabcolsep}{2pt}
\footnotesize
\begin{tabular*}{\textwidth}{@{\extracolsep{\fill}} l c cccccc cccccc}
\toprule
& & \multicolumn{6}{c}{DL3DV (141 routes)} & \multicolumn{6}{c}{RealEstate10K (150 routes)} \\
\cmidrule(lr){3-8} \cmidrule(lr){9-14}
& & \multicolumn{3}{c}{Revisit consistency} & \multicolumn{2}{c}{Camera error} & Realism & \multicolumn{3}{c}{Revisit consistency} & \multicolumn{2}{c}{Camera error} & Realism \\
\cmidrule(lr){3-5} \cmidrule(lr){6-7} \cmidrule(lr){8-8} \cmidrule(lr){9-11} \cmidrule(lr){12-13} \cmidrule(lr){14-14}
Method & Steps & PSNR$\uparrow$ & SSIM$\uparrow$ & LPIPS$\downarrow$ & Trans.$\downarrow$ & Rot.$\downarrow$ & FID$\downarrow$ & PSNR$\uparrow$ & SSIM$\uparrow$ & LPIPS$\downarrow$ & Trans.$\downarrow$ & Rot.$\downarrow$ & FID$\downarrow$ \\
\midrule
HY-WorldPlay~\cite{sun2025worldplay}, distilled & 4 & 12.53 & 0.329 & 0.596 & 10.23 & 48.19 & 34.9 & 16.27 & 0.589 & 0.387 & 10.58 & 14.42 & 26.9 \\
HY-WorldPlay~\cite{sun2025worldplay}, full      & 50 & 11.46 & 0.278 & 0.651 & 10.38 & 47.32 & 31.8 & 13.97 & 0.482 & 0.493 & 10.12 & 13.02 & 20.9 \\
\midrule
WorldCrafter~\cite{yu2026worldcrafter}, fast    & 6 & 16.07 & 0.490 & 0.379 & 1.78 & 11.18 & 23.3 & 21.93 & 0.763 & 0.160 & 1.60 & 2.34 & 23.6 \\
WorldCrafter~\cite{yu2026worldcrafter}, base    & 50 & 14.72 & 0.429 & 0.468 & 2.85 & 14.60 & 24.2 & 21.76 & 0.760 & 0.191 & 2.16 & 2.12 & 21.5 \\
\bottomrule
\end{tabular*}
\end{table*}

\parhead{50-step models of the baselines.}
HY-WorldPlay and WorldCrafter also release models that sample 50 steps per call. We compare them with the
few-step versions of the main comparison on the same routes (\cref{tab:fullmodels}). On both datasets, the 50-step models are less consistent on revisits than the few-step ones. The same holds for \paper, whose four-step student is
more consistent on revisits than the full model, at a higher FID (Table 1 of the main paper).

\begin{table}[!t]
\centering
\caption{\textbf{The 3D output} on the 141 DL3DV routes, rendered at held-out frames of the route and compared with the generated and the real
frames. Top, the 3D output, where the scene $\M_K$ of \paper reproduces its generated frames far more closely than
Lyra~2.0's reconstruction. Bottom, a 3D Gaussian scene fitted to each video in the same way,
which fits our video more closely than those of the baselines.}
\label{tab:scene3d}
\footnotesize
\setlength{\tabcolsep}{4pt}
\resizebox{\linewidth}{!}{%
\begin{tabular}{l cc cc}
\toprule
& \multicolumn{2}{c}{vs.\ generated} & \multicolumn{2}{c}{vs.\ real} \\
\cmidrule(lr){2-3} \cmidrule(lr){4-5}
3D scene & PSNR$\uparrow$ & LPIPS$\downarrow$ & PSNR$\uparrow$ & LPIPS$\downarrow$ \\
\midrule
Lyra 2.0, reconstruction of its video~\cite{shen2026lyra2} & 15.04 & 0.525 & 12.74 & 0.625 \\
\paper, per-segment Gaussians appended & 15.03 & 0.550 & 13.07 & 0.645 \\
\paper, scene $\M_K$ & \textbf{22.14} & \textbf{0.306} & \textbf{13.78} & \textbf{0.544} \\
\midrule
\multicolumn{5}{l}{\emph{Per-scene 3D Gaussian fit to each video}} \\
Real frames & 26.91 & 0.132 & -- & -- \\
WorldCrafter~\cite{yu2026worldcrafter} & 18.64 & 0.332 & 11.70 & 0.641 \\
GEN3C~\cite{ren2025gen3c} & 21.82 & 0.310 & 13.09 & 0.609 \\
Lyra 2.0~\cite{shen2026lyra2} & 20.54 & 0.318 & 13.11 & 0.586 \\
\paper & \textbf{24.48} & \textbf{0.192} & \textbf{13.71} & \textbf{0.525} \\
\bottomrule
\end{tabular}}
\end{table}

\parhead{The 3D output.}
After the last update, $\M_K$ is the 3D scene of the route. We evaluate it on the 141 DL3DV routes in two ways (\cref{tab:scene3d}).
First, we render the 3D output at held-out frames of the route and compare it with its generated frames
and with the real frames. This output is $\M_K$ for \paper and the reconstruction of its own video with its released pipeline for Lyra~2.0, and appending the
per-segment Gaussians of our video without the updater serves as an ablation. Second, we apply the per-scene 3D Gaussian fit of Recon. to
our video and those of three baselines, which compares the videos independently of how a 3D output is built, since a video consistent with one 3D scene is
fitted closely. At held-out frames, $\M_K$ reproduces the generated frames far more closely than the reconstruction that Lyra~2.0
builds from its video (22.14 against 15.04\,dB PSNR), and it needs no time after generation. Appending the
per-segment Gaussians without the updater yields no consistent scene (15.03\,dB). Under the same per-scene fit, our video is fitted more
closely than those of the three baselines (24.48\,dB PSNR, 2.7\,dB above the best of them). For display only, the renderings of the whole scene in Figures 1, 2 and 4 of the main paper leave out oversized, elongated and
isolated Gaussians, those without multi-view support and the farthest of each view. All metrics use the full scene.

\subsection{Online reconstruction}
\label{sec:supp_online}
\begin{figure}[t]
\centering
\includegraphics[width=\linewidth]{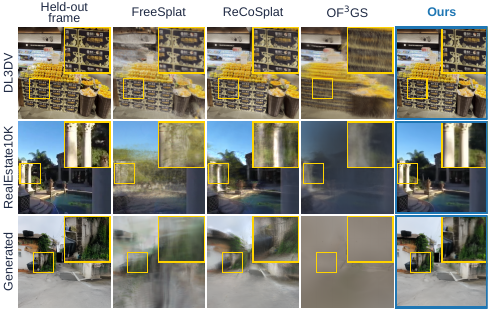}
\par\vspace{-4pt}
\caption{\textbf{Online reconstruction from video} at held-out frames of a DL3DV scene, a RealEstate10K clip and a video generated by \paper
(rows). The \paper updater keeps textures and thin structures that the baselines blur or double.}
\label{fig:online}
\par\vspace{-6pt}
\end{figure}

\Cref{fig:online} compares our updater with the baselines on real and generated video, where it keeps textures and thin structures
that the baselines blur or double.

\subsection{Ablation studies}
\label{sec:supp_ablations}
\begin{table}[!t]
\centering
\caption{\textbf{Fixed update rules on real video}, with every fourth frame of the 141 DL3DV benchmark videos written into one scene in order.
Only the \paper updater stays accurate until the last update, after which every fixed rule has at least twice its LPIPS. The scene is
compared with the held-out real frames right after the first update that reaches past them (newest segment) and after the last update.}
\label{tab:write}
\footnotesize
\setlength{\tabcolsep}{6pt}
\begin{tabular}{l cc}
\toprule
& \multicolumn{2}{c}{LPIPS$\downarrow$} \\
\cmidrule(lr){2-3}
Update & newest segment & all segments, end \\
\midrule
Append every segment & 0.505 & 0.606 \\
Fill holes only & 0.526 & 0.534 \\
Overwrite with newest views & 0.233 & 0.486 \\
Overwrite only if $1.5{\times}$ finer & 0.451 & 0.477 \\
\midrule
\paper updater & \textbf{0.222} & \textbf{0.225} \\
\bottomrule
\end{tabular}
\end{table}

\parhead{Fixed update rules.}
For the rule rows of the scene update ablation, we reconstruct each segment alone with the updater's network and merge it into the scene by
a fixed rule, where a view is finer than another if it observes the surface with a smaller pixel footprint. We also run every rule on real
video, where all rules receive the same frames and the real frames at held-out cameras are known (\cref{tab:write}). Overwriting with the newest views comes close to the updater
right after each update, but its LPIPS doubles by the end. Every rule ends with at least twice the LPIPS of the updater, whose
LPIPS barely changes.

\parhead{Scene conditioning.}
In the ablation without scene conditioning (\cref{tab:abl_gen}), we retain the camera rays and all context frames, including the overlapping keyframes.

\parhead{Shift tests.}
For the shift tests of the main paper, we generate the outgoing half of the 141 DL3DV routes from the real context frames and
scene, once unchanged and once with a shifted input, and compare the two runs. In the first two tests, we apply one random 2D similarity per
segment, which moves the image by about 30 pixels on average, to the recent context frames or to the scene condition. To measure how much of a shift the generated
frames follow, we warp the frames of the unchanged run by a fraction $\alpha$ of the similarity and take the $\alpha$ at which
they come closest to the frames of the shifted run. The generated frames do not follow a shift of the recent context frames at all
($\alpha=0$) and follow 99\% of a shift of the scene condition ($\alpha=0.99$). In the third test, we shift the Gaussians of the most recently written segment in 3D
before the scene condition is rendered, so that the condition is wrong only where these Gaussians are seen. Over the pixels where the condition changes by
more than 0.1, the generated frames change by 21\% of the change of the condition, and their error against the real
frames rises by 0.023, against 0.091 for the condition. The generator thus follows the scene condition rather than the recent
context frames, and only partly follows an error confined to the newest part of the scene.

\subsection{Multi-view input}
\label{sec:supp_multiview}
\begin{figure*}[t]
\centering
\includegraphics[width=\textwidth]{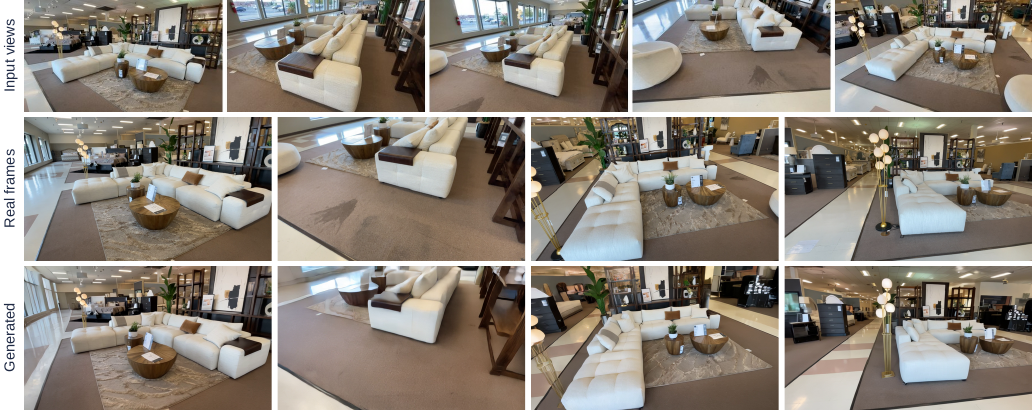}
\par\vspace{-4pt}
\caption{\textbf{Generation from multi-view input} on a scene of the DL3DV benchmark. The updater writes five real views (top) into the
initial scene. On the return, the frames that \paper generates (bottom) agree with the real frames at the same cameras (middle), none of
which is an input view.}
\label{fig:multiview}
\end{figure*}

The scene can also start from several real views instead of a single image. On a scene of the DL3DV benchmark, we write five real
views that see the first half of the outgoing route into the initial scene with the updater and generate the route from the input image
(\cref{fig:multiview}). On the return, the generated frames agree with the real frames at the same cameras.

\section{Scene size and runtime}
\label{sec:supp_storage}
On the DL3DV routes, the scene holds 2.5M Gaussians after all 481 frames. On one H100, a 32-frame segment takes 10.8\,s on average, of which 7.3\,s are the 15 sampling steps, 0.9\,s the update and most of the rest the read and the decoding.
With the four-step student, sampling takes 1.0\,s of its 4.4\,s per segment.

\section{Limitations and future work}
\label{sec:supp_limitations}
Like other world models with a 3D memory~\cite{ren2025gen3c,shen2026lyra2}, \paper keeps one static scene, so its consistency on revisits applies to the static content of a scene. Moving content, such as people, vehicles or flowing water, has no state of its own in the scene and
is written where the keyframes see it, so its motion is not carried across a revisit. \paper also shares the depth prior of its components with methods that
build their memory from monocular depth~\cite{ren2025gen3c,shen2026lyra2}. The scene starts from the monocular depth of the input image, and the updater revises local errors of the scene as new
views overlap them. However, it still cannot recover from an initial depth prior that is wrong throughout.
Finally, the four-step student generates about 7 frames per second on one H100, which does not yet meet applications with
strict latency requirements. Since the scene is kept online, the part of it explored so far can already be rendered at interactive
rates at any time during generation, but newly explored regions still wait for the generator.

\parhead{Future work.}
Moving content and latency can be addressed by advances that are orthogonal to how \paper reads and writes the scene. A 4D
representation, whose Gaussians change over time, could take the place of the static scene and carry revisit consistency to moving
content, and faster video diffusion models would bring online 3D world generation to interactive rates.

\section{Experimental details}
\label{sec:supp_details}
The full model and the student use the same context and scene updater. The full model uses 15 sampling steps with scene guidance, and the student uses four steps without guidance.

\subsection{Benchmarks}
\label{sec:supp_benchmarks}
\parhead{DL3DV and RealEstate10K.}
We use all 141 scenes of the DL3DV benchmark~\cite{ling2024dl3dv}. Each scene provides an out-and-back route of 481 frames, the input image, 240 frames along the
scene's own camera trajectory and then the same cameras in reverse. The 31 scenes whose trajectories circle
a common focus also provide an orbit route of 257 frames, the input image and 256 frames along their own trajectory, which completes a full turn and continues past its
start. On RealEstate10K~\cite{zhou2018stereo}, we use 150 test clips
in which the camera moves at least one median scene depth and the scene is at most 8\,m deep, each yielding a route of 225 frames, the input
image, 112 frames out and the same cameras back.

\parhead{Out-of-domain scenes.}
The routes use the train and truck scenes of Tanks and Temples~\cite{knapitsch2017tanks} and the Mip-NeRF 360 scenes~\cite{barron2022mipnerf360} except stump, whose 125 photos are too few
for a route. Since these captures are sparser in time than video, we interpolate their cameras to the camera speed of video.

\parhead{Online reconstruction.}
On each of the nine Mip-NeRF 360 scenes, whose photos are sparser than video, we integrate all frames outside the standard test split in order and hold out the test
frames.

\subsection{Metrics}
\label{sec:supp_metrics}
\parhead{Generated videos.}
We evaluate all methods at $832{\times}480$ ($640{\times}352$ on RealEstate10K) and compute every metric on the central region that
all methods generate, $720{\times}456$ ($552{\times}350$ on RealEstate10K), since methods with another native aspect ratio generate a crop of
this view. FID and revisit consistency pool all frames and frame pairs over the scenes, about 34{,}000 outgoing frames on DL3DV. For Recon., we initialize 3D Gaussians with one Gaussian per pixel from DA3~\cite{lin2025da3} at the commanded
cameras of every fourth outgoing frame, fit them to these frames for 1{,}000 steps and compare their renderings with the remaining
outgoing frames. For Closure, we initialize the Gaussians in the same way from the frames of the full turn of an orbit,
fit them to these frames and compare their renderings with the frames from $360^\circ$ on, where the route continues past its start. The translation error aligns the camera centers that DA3
recovers for every fourth frame to the commanded ones by a similarity transform. The rotation error is the angle between the
recovered and the commanded rotation of each frame relative to the first frame, without alignment, as in CameraCtrl~\cite{he2024cameractrl}, averaged over the frames instead of summed.

\parhead{Online reconstruction.}
Since the methods take inputs of different aspect ratios, we evaluate all of them on the center square of the frames.

\subsection{Baselines}
\label{sec:supp_baselines}
\parhead{World models.}
Every baseline starts from the same input image and receives our route, one camera per generated frame. A model that generates
a fixed number of frames per call receives the route padded with its last camera, and the padding is dropped. Every model runs at the
native resolution of its release, receives the input scaled and center-cropped to it, and its frames are mapped back to the evaluation resolution.
Models that take metric poses receive our translations rescaled by the metric depth of the input, and models with their own depth
estimator receive them in its units. All runs use the released settings and the same caption.
HY-WorldPlay~\cite{sun2025worldplay} runs its autoregressive distilled action model, with our cameras
through its pose input.
SANA-WM~\cite{zhu2026sanawm} runs its bidirectional 2.6B model with the refiner, with a camera and intrinsics
per frame.
LingBot-World~2.0~\cite{robbyant2026lingbot2} runs its 14B causal fast model.
WorldCrafter~\cite{yu2026worldcrafter} runs its fast model with the field of view of our intrinsics and our cameras.
GEN3C~\cite{ren2025gen3c} runs Gen3C-Cosmos-7B with its cache built from monocular depth.
SPMem~\cite{wu2025spmem} runs its released code and checkpoint from a static video of the input image, with the motion of our route applied to its own pose estimate of the last frame.
Spatia~\cite{zhao2026spatia} runs its released model.
\par\newpage\noindent Lyra~2.0~\cite{shen2026lyra2} runs its custom-trajectory inference with our translations rescaled to its depth.
Matrix-Game~3.5~\cite{liu2026matrixgame35} runs its base first-person model, and our translations are given in the metric scale of DA3-Nested, which it also uses for the depth of its memory.

\parhead{Online reconstruction.}
FreeSplat~\cite{wang2024freesplat}, ReSplat~\cite{xu2025resplat}, ReCoSplat~\cite{cheng2026recosplat} in its posed mode and our updater receive the ground-truth cameras. OF$^3$GS~\cite{chen2026of3gs} takes no cameras and is rendered at its own estimates of the held-out cameras. FreeSplat encodes all integrated frames at once.
We run ReSplat on the views of each update alone and append its Gaussians.

\section*{Use of AI tools}
We used Claude and Codex to help edit the manuscript, search the literature, prepare figures, develop code and interpret results. We used Qwen-Image-2.1 only to generate some input images. The authors reviewed the AI-assisted work and take responsibility for the results and claims.

\end{document}